\pdfoutput=1
\documentclass{article}
\usepackage{arxiv,times}

\usepackage{amsmath,amsfonts,bm}

\def\eqref#1{equation~\ref{#1}}

\def\1{\bm{1}}

\DeclareMathAlphabet{\mathsfit}{\encodingdefault}{\sfdefault}{m}{sl}
\SetMathAlphabet{\mathsfit}{bold}{\encodingdefault}{\sfdefault}{bx}{n}

\usepackage{graphicx}
\usepackage{booktabs}
\usepackage{subcaption}
\usepackage{hyperref}
\usepackage{url}
\usepackage[table]{xcolor}
\usepackage{natbib}
\hypersetup{
  pdftitle={DLL: Deep Latent Learning via Layer-Wise Latent Supervision},
  pdfauthor={Hengda Bao, Jingfei Fang, Qianyu Chen, Lei Gao}
}

\definecolor{tableblue}{RGB}{225, 243, 250}
\definecolor{tablegray}{RGB}{230, 230, 230}

\title{DLL: Deep Latent Learning via Layer-Wise Latent Supervision}

\author{%
\begin{tabular}[t]{@{}p{0.44\textwidth}@{\hspace{0.06\textwidth}}p{0.44\textwidth}@{}}
Hengda Bao\textsuperscript{*}\newline
\normalfont\texttt{inf.turing@gmail.com} &
Jingfei Fang\textsuperscript{*,\dag}\newline
\normalfont\texttt{jf3420@columbia.edu} \\
\rule{0pt}{24pt}Qianyu Chen\newline
\normalfont\texttt{chenqianyu070@sf-express.com} &
Lei Gao\newline
\normalfont\texttt{gaolei1@sf-express.com}
\end{tabular}}

\begin{document}

\maketitle
\begingroup
\renewcommand{\thefootnote}{\fnsymbol{footnote}}
\footnotetext[1]{Equal contribution.}
\footnotetext[2]{Corresponding author: Jingfei Fang, \texttt{jf3420@columbia.edu}.}
\endgroup

\begin{abstract}
Traditional autoregressive predictive learning paradigms rely primarily on surface-level 
observable objectives, such as next discrete tokens or future continuous values.
This paper argues that observable samples induce additional targets in the 
deep latent space, namely the contextualized representations embedded in deep layers.
We propose \textbf{Deep Latent Learning (DLL)}. DLL trains the model to simultaneously 
predict what the next observable target is and how that target should be represented in 
the deep latent space. We emphasize the necessity of supervising deep layer-wise representations, 
as deep layers leverage sequence-wide context through attention mechanisms far more effectively 
than shallow layers. 
To complement deep latent supervision, DLL introduces a 
self-purification module that anchors latent targets to the observables to 
prevent representation collapse. DLL yields robust improvements on
established benchmarks across three domains,
such as ImageNet-1K in computer vision, TableBench in natural language processing, and 
GIFT-Eval in time series forecasting.
\end{abstract}

\section{Introduction}
\label{introduction}

Classical supervised learning is bound to
labeled pairs \((x, y)\), where \(y\) is a target with explicit guidance defined by
humans or specific tasks. In autoregressive tasks, self-supervised learning expands 
the sources of supervised objectives: 
instead of relying on external labels, it explores training targets from
\(x\) itself through masked input, next-token prediction, or next-step prediction
\citep{devlin2019bert,radford2019language,brown2020language,he2022masked}. 
However, mainstream self-supervised objectives still primarily come from surface-level 
observable targets. In computer vision, targets are typically future pixel values; 
in language models, they are future discrete tokens;
in time series forecasting, they are future numerical values or data patches. 
While surface-level objectives have proven fruitful in autoregressive self-supervised
tasks, they inherently suffer from surface noise and task-irrelevant stochasticity.
Raw surface observations—such as pixel-level illumination fluctuations in vision, 
sub-word lexical variations in text, or sensor measurement noise in time series—are 
impaired by noisy details that do not reflect the underlying state dynamics.
In contrast, latent space supervision focuses on continuous structural transitions
rather than surface-level fluctuations in autoregressive 
tasks \citep{baevski2022data2vec, assran2023self}.

We introduce \textbf{Deep Latent Learning (DLL)}, which harmonizes supervision from both observable 
and deep latent prediction targets. This dual-objective design allows the model to capture 
high-level contextual semantics without sacrificing fine-grained observable details.

However, a fundamental architectural question remains: where within the network hierarchy should latent targets be extracted?
We argue the necessity of supervising layer-wise representations, as deeper layers capture 
increasingly richer contextual semantics while the underlying representation space continuously
evolves across layers.
Mirroring the historic development from static word embeddings 
(e.g., Word2Vec \citep{mikolov2013distributed}) to fully 
contextualized representations (e.g., BERT \citep{devlin2019bert}), 
we highlight the critical role of contextual 
incorporation within deeper model layers \citep{ethayarajh2019how}. 

Whereas deep latent targets provide richer supervisory signals, it is essential that they
remain anchored to observable targets to prevent drifting into degenerate states. 
This anchoring is particularly critical for deep-layer latent space, as representations naturally 
diverge from raw surface targets with increasing network depth \citep{grill2020bootstrap, jing2022understanding}, making them increasingly susceptible to
representation collapse.
Our approach introduces a lightweight self-purification module combined with the stop-gradient
mechanism. The self-purification module \textit{purifies} the latent targets by anchoring them to 
observable targets so that high-level representations do not become unconstrained.
The stop-gradient mechanism severs collapsing feedback loops during backpropagation \citep{chen2021exploring}.

Through extensive experiments, we demonstrate that DLL achieves robust improvements across three domains:
\begin{itemize}
\item \textbf{Computer Vision:}
DLL outperforms other top-tier ViT-B/ViT-L backbone models 
like MAE \citep{he2022masked}, JEPA \citep{assran2023self} and DINO \citep{caron2021emerging},
on the ImageNet-1K benchmark \citep{russakovsky2015imagenet};
\item \textbf{Natural Language Processing:}
DLL achieves a higher score than baseline models
on the TableBench benchmark \citep{wu2025tablebench} and cybersecurity benchmarks
CTI-MCQ and CTI-RCM \citep{alam2024ctibench}; \item \textbf{Time Series Forecasting:}
DLL surpasses the baseline version during post-training with Toto-2.0-313m 
and Toto-2.0-2.5B \citep{khwaja2026toto2} on the GIFT-Eval 
benchmark \citep{aksu2024gifteval}, and achieves superior forecasting 
performance in experiments on Chronos datasets \citep{ansari2024chronos}
and TSlib \citep{tslib2023}.
\end{itemize}

\section{Related Work}
\label{related_work}

\paragraph{Latent Representation Prediction.}
Joint-embedding predictive architectures motivate prediction in representation space
rather than reconstructing surface-level observations.
Image Joint-Embedding Predictive Architecture (I-JEPA) 
and Next-Embedding Prediction Autoregression (NEPA)
validate this idea in image representation learning
\citep{assran2023self, xu2025nepa, lecun2022path}.
While I-JEPA solely leverages the final layer output as its supervisory objective, DLL enforces
layer-wise supervision, directly benefiting from the progressive representation evolution across 
network layers \citep{assran2023self, ethayarajh2019how}. 
Furthermore, I-JEPA remains a masked non-autoregressive paradigm like Masked Autoencoders (MAE),
while DLL adopts a next-step autoregressive architecture \citep{assran2023self, he2022masked}.
Whereas NEPA also adopts a next embedding prediction paradigm \citep{xu2025nepa}, it employs solely the first-layer
embedding as the training objective. Meanwhile, DLL enforces layer-wise latent supervision
that encompasses deeper network layers, effectively capturing the rich, sequence-wide contextual 
semantics that progressively emerge across depth \citep{xu2025nepa, ethayarajh2019how}.

\paragraph{Representation Collapse and Target Stabilization.}
A fundamental challenge in latent space learning is representation collapse, 
where the network output degenerates into trivial states.
In order to prevent representation collapse,
I-JEPA \citep{assran2023self} and BYOL \citep{grill2020bootstrap} employ an 
asymmetric architecture between the input and target 
encoders via Exponential Moving Average (EMA \citep{tarvainen2017mean}) on the target encoder.
In contrast, DLL introduces a self-purification module that keeps the latent targets
anchored to the observables, intrinsically preventing representation collapse. Consequently, DLL
eliminates the substantial memory overhead of maintaining an EMA target network.
Whereas NEPA \citep{xu2025nepa} primarily leverages the stop-gradient mechanism on the target embedding to prevent 
degenerate trivial solutions, DLL also employs a stop-gradient on the latent targets.
Alternative approaches, such as VICReg \citep{bardes2022vicreg}, enforce explicit 
variance-covariance regularizations on embeddings.

\paragraph{Deep Feature Dynamics and Contextual Aggregation.}
The spatial evolution of internal representations across Transformer layers 
has been extensively studied. 
It is revealed that Transformer architectures naturally mirror classical processing pipelines, 
where shallow layers encode local, surface-level syntax while higher layers progressively 
consolidate complex, sequence-wide contextual semantics \citep{tenney2019bert}. 
It is also demonstrated that representation 
contextualization increases with network depth, alongside an inherent phenomenon where 
deeper-layer representations tend to cluster along a few dominant directions in the latent space
(i.e., anisotropy) \citep{ethayarajh2019how}. 
These insights collectively motivate the design of DLL: supervising shallow 
layers alone remains limited in capturing high-level contextual transitions, 
whereas enforcing supervision directly over deep layer-wise targets explicitly 
capitalizes on high-level semantic aggregation across network layers. 

\section{Method}
\label{method}

\begin{figure}[htbp]
    \centering
    \includegraphics[width=0.98\linewidth]{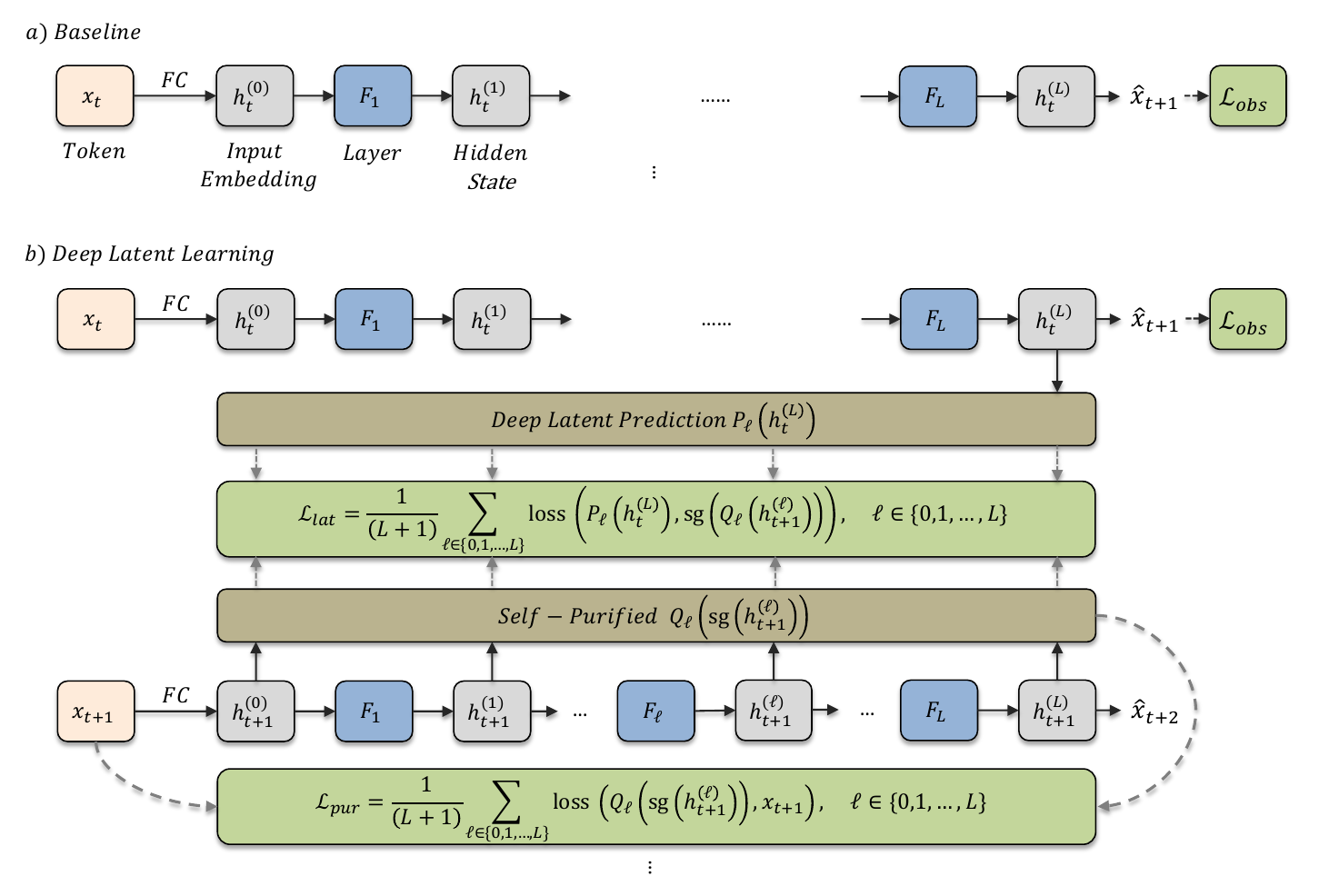}
    \caption{\textbf{DLL training framework}. 
    \textit{a) Baseline} predicts the next observable target from 
    the inputs of the current step and previous time steps, 
    supervised by the observable loss $\mathcal{L}_{\mathrm{obs}}$.
    \textit{b) Deep Latent Learning} additionally feeds the next-step ground-truth
    target through the layers to obtain layer-wise target representations.
    The self-purification module $Q_\ell(\cdot)$
    anchors these latent targets
    to the observable targets with the self-purification loss $\mathcal{L}_{\mathrm{pur}}$.
    The deep latent prediction module $P_\ell(\cdot)$
    is applied on the last-layer
    hidden state of the current step to 
    predict the self-purified latent targets of the next step,
    supervised by the latent loss $\mathcal{L}_{\mathrm{lat}}$.
    For simplicity, $Q_\ell(\cdot)$ and $P_\ell(\cdot)$
    can be a linear layer or an MLP.
    }
    \label{fig:dll_overview}
\end{figure}

Figure~\ref{fig:dll_overview} illustrates the training framework of \textbf{Deep Latent Learning (DLL)}.
DLL augments a standard next-step autoregressive predictor with deep latent target 
supervision during training. 
The model is trained to predict both the next observable target and the next layer-wise 
latent representations.
The self-purification module keeps the next layer-wise latent representations anchored
to the next observable target.
DLL-specific modules are used only during training and introduce no inference-time cost.

\subsection{Observable Targets Prediction}
The baseline model uses the output \(\hat{x}_{t+1}\) at the current step \(t\) as 
prediction of
the observable target \(x_{t+1}\) at the next step \(t+1\),
supervised with the observable loss $\mathcal{L}_{\mathrm{obs}}$:
\begin{equation}
    \mathcal{L}_{\mathrm{obs}}
    =
    \operatorname{loss}\!\left(
        \hat{x}_{t+1},
        x_{t+1}
    \right).
\end{equation}

The indices \(t\) and \(t+1\) are used only for exposition; the model operates on the full sequence.

\subsection{Self-Purification Module on Latent Targets}
While DLL preserves the observable loss 
$\mathcal{L}_{\mathrm{obs}}$,
it extends supervisory objectives into deep layer-wise latent representations.
Suppose we have a causal decoder backbone with layers $\ell \in \{1,\ldots,L\}$. 
Let $E(\cdot)$ be the input embedding or the output of layer \(0\), 
$F_\ell(\cdot)$ be the function of layer \(\ell\), 
and \(h_{t+1}^{(\ell)}\) be the hidden state
as the output of  layer \(\ell\) at the next step \(t+1\):
\begin{equation}
    h_{t+1}^{(0)} = E(x_{t+1}),
    \qquad
    h_{t+1}^{(\ell)}
    =
    F_\ell\!\left(h_{t+1}^{(\ell-1)}\right),
    \quad
    \ell \in \{1,\ldots,L\}.
\end{equation}
Here, \(F_\ell(h_{t+1}^{(\ell-1)})\) stands for the step-\((t+1)\) 
output of layer \(\ell\) under the architecture's causal masking. 
With causal masking, the layer update for step \(t+1\) can only leverage previous 
steps $\{0,\ldots,t+1\}$. 

DLL introduces the self-purification module $Q_\ell(\cdot)$ 
for each layer $\ell \in \{0,\ldots,L\}$, 
anchoring the layer-wise latent targets
to the observable target \(x_{t+1}\) with the self-purification loss $\mathcal{L}_{\mathrm{pur}}$:
\begin{equation}
    \mathcal{L}_{\mathrm{pur}}
    =
    \frac{1}{(L+1)}
    \sum_{\ell \in \{0,1,\ldots,L\}}
    \operatorname{loss}\!\left(
        Q_\ell\!\left(\mathrm{sg}\!\left(h_{t+1}^{(\ell)}\right)\right),
        x_{t+1}
    \right),
    \qquad
    \ell \in \{0,1,\ldots,L\},
\end{equation}
where $\mathrm{sg}(\cdot)$ is the stop-gradient operator that
prevents \(\mathcal{L}_{\mathrm{pur}}\) from updating the hidden states
$h_{t+1}^{(\ell)}, \ell \in \{0,1,\ldots,L\}$.

\subsection{Deep Latent Targets Prediction}
\label{deep_latent_targets_prediction}
For each $\ell \in \{0,\ldots,L\}$, 
the deep latent prediction module $P_\ell(\cdot)$ maps 
the final-layer hidden state \(h_t^{(L)}\) at the current step \(t\)
to predict the self-purified latent targets 
$Q_\ell\!\left(h_{t+1}^{(\ell)}\right), \ell \in \{0,1,\ldots,L\}$
at the next step, supervised by the latent loss $\mathcal{L}_{\mathrm{lat}}$:
\begin{equation}
    \mathcal{L}_{\mathrm{lat}}
    =
    \frac{1}{(L+1)}
    \sum_{\ell \in \{0,1,\ldots,L\}}
    \operatorname{loss}\!\left(
        P_\ell\!\left(h_t^{(L)}\right),
        \mathrm{sg}\!\left(
            Q_\ell\!\left(h_{t+1}^{(\ell)}\right)
        \right)
    \right),
    \qquad
    \ell \in \{0,1,\ldots,L\},
\end{equation}
where $Q_\ell\!\left(h_{t+1}^{(\ell)}\right)$
is the self-purified latent target of layer \(\ell\) at the next step \(t+1\).
The $\mathrm{sg}(\cdot)$ stop-gradient operator prevents \(\mathcal{L}_{\mathrm{lat}}\) 
from updating the self-purified latent targets.

\subsection{Training Objective}
\label{training_objective}
The final training objective is:
\begin{equation}
    \mathcal{L}
    =
    \mathcal{L}_{\mathrm{obs}}
    +
    \mathcal{L}_{\mathrm{lat}}
    +
    \mathcal{L}_{\mathrm{pur}},
\end{equation}
with the observable loss $\mathcal{L}_{\mathrm{obs}}$, 
the latent loss $\mathcal{L}_{\mathrm{lat}}$, 
and the self-purification loss $\mathcal{L}_{\mathrm{pur}}$.
In most cases, the loss functions are consistent 
at the same scale.

DLL-specific loss terms, namely $\mathcal{L}_{\mathrm{lat}}$
and $\mathcal{L}_{\mathrm{pur}}$,
are applied only during training and introduce no inference-time overhead.

\section{Experiments}
\label{experiments}

We evaluate DLL across three domains with established benchmarks:
\begin{itemize}
   \item \textbf{Computer Vision}: 
    In Section~\ref{imagenet_classification}, we follow standard protocols \citep{bao2022beit, xu2025nepa, he2022masked} to pre-train DLL from scratch and fine-tune it on ImageNet-1K \citep{russakovsky2015imagenet} for image classification, comparing its performance against canonical models like MAE \citep{he2022masked}, JEPA \citep{assran2023self}, and NEPA \citep{xu2025nepa}.
   \item \textbf{Natural Language Processing}: 
   In Sections~\ref{tablebench} and \ref{cyber}, we apply DLL to LoRA \citep{hu2021lora} fine-tune Qwen3-4B-Instruct-2507 \citep{qwen3technicalreport} and evaluate on TableBench \citep{wu2025tablebench}, CTI-MCQ and CTI-RCM \citep{alam2024ctibench}, respectively. DLL is evaluated against the ablation baseline trained using only the observable loss $\mathcal{L}_{\mathrm{obs}}$, namely cross-entropy. 

   \item \textbf{Time Series Forecasting}: 
   In Section~\ref{gift_eval}, we post-train time series foundation models Toto-2.0-313m and Toto-2.0-2.5B,
   and evaluate on the GIFT-Eval benchmark \citep{aksu2024gifteval}.  DLL is compared against the ablation baseline trained using only the observable loss $\mathcal{L}_{\mathrm{obs}}$ (i.e. pinball loss). In Section~\ref{chronos_datasets}, we train DLL of different backbones from scratch on Chronos datasets \citep{ansari2024chronos}
   and TSlib \citep{tslib2023}, evaluating them on the test splits against the corresponding $\mathcal{L}_{\mathrm{obs}}$-only ablation baseline.
\end{itemize}

\subsection{ImageNet-1K Classification}
\label{imagenet_classification}

We evaluate DLL on the ImageNet-1K dataset, adopting
an autoregressive paradigm with a standard Vision Transformer (ViT) backbone \citep{dosovitskiy2021an}
and causal attention masking. 
Images are divided into patches, converted into a sequence of patch embeddings.
As described in Section~\ref{method}, both the inputs and the targets share a same network
to generate representations of patches.
Following a similar experimental setting to NEPA \citep{xu2025nepa}, 
we set the patch size to $14 \times 14$ 
and the batch size to 4096, adopt an exponential moving average 
(EMA \citep{tarvainen2017mean}) model,
and pre-train for 1600 and 800 epochs on ViT-Base and ViT-Large, respectively
(detailed configurations in Appendix~\ref{app:imagenet-config}).
We first pre-train from scratch on the ImageNet-1K dataset without labels, then we fine-tune
it on the labeled ImageNet-1K dataset. The classification head is simply a linear layer,
the latent prediction module $P_\ell(\cdot)$ and the self-purification module
$Q_\ell(\cdot)$ are both MLPs.
The loss terms of DLL ($\mathcal{L}_{\mathrm{obs}},
\mathcal{L}_{\mathrm{lat}}$, and $\mathcal{L}_{\mathrm{pur}}$)
are uniformly formulated as negative cosine similarity in pre-training and
cross-entropy in fine-tuning (following NEPA \citep{xu2025nepa}).

Results are reported in Table~\ref{tab:cv_comparison}. DLL achieves the highest Top-1 accuracy on ImageNet-1K classification compared to established models such as NEPA \citep{xu2025nepa}, MAE \citep{he2022masked}, and JEPA \citep{assran2023self}, reaching \textbf{83.9\%} on ViT-Base and \textbf{86.0\%} on ViT-Large. 
In Appendix~\ref{app:condition-number}, we also provide a 2-norm condition number analysis of representation collapse against NEPA-Base \citep{xu2025nepa, jing2022understanding}.

\begin{table}[htbp]
\centering
\caption{
    \textbf{Top-1 accuracy comparison of self-supervised models 
    on ImageNet-1K classification.} 
    All non-DLL results (marked by \textsuperscript{*})
    are directly taken from NEPA \citep{xu2025nepa},
    including its own method and its reproduced baselines.
    Results are grouped by the backbone scale into ViT-B and ViT-L.
    \textbf{Bold} indicates the best accuracy within each backbone scale.
    }
\label{tab:cv_comparison}
\small
\resizebox{\linewidth}{!}{%
\begin{tabular}{lllcc}
\toprule
\textbf{Model} & \textbf{Pre-train Task} & \textbf{Decoder} & \textbf{Epochs} & \textbf{Acc (\%)} \\
\midrule
\multicolumn{5}{l}{\textbf{ViT-B}} \\
\midrule
BEiT-B\textsuperscript{*} \citep{bao2022beit} & masked token pred & linear pred. head & 800 & 83.4 \\
DINO-B\textsuperscript{*} \citep{caron2021emerging} & self-distillation & mlp proj. head & 1600 & 83.6 \\
MAE-B\textsuperscript{*} \citep{he2022masked} & masked pixel pred & transformer decoder & 1600 & 83.6 \\
NEPA-B\textsuperscript{*} \citep{xu2025nepa} & autoreg. embed pred & none & 1600 & 83.8 \\
\rowcolor{tableblue} \textbf{DLL-B} & autoreg. latent \& pixel pred & none & 1600 & \textbf{83.9} \\
\midrule
\multicolumn{5}{l}{\textbf{ViT-L}} \\
\midrule
iBot-L\textsuperscript{*} \citep{zhou2022ibot} & self-dist \& masked token pred & mlp proj. head & 1000 & 84.8 \\
BEiT-L\textsuperscript{*} \citep{bao2022beit} & masked token pred & linear pred. head & 800 & 85.2 \\
JEPA-L\textsuperscript{*} \citep{assran2023self} & masked embed pred & transformer predictor & 300 & 85.2 \\
NEPA-L\textsuperscript{*} \citep{xu2025nepa} & autoreg. embed pred & none & 800 & 85.3 \\
MAE-L\textsuperscript{*} \citep{he2022masked} & masked pixel pred & transformer decoder & 1600 & 85.6 \\
\rowcolor{tableblue} \textbf{DLL-L} & autoreg. latent \& pixel pred & none & 800 & \textbf{86.0} \\
\bottomrule
\end{tabular}}
\end{table}

\subsection{LoRA Fine-tuning on TableBench}
\label{tablebench}
We apply DLL to LoRA \citep{hu2021lora} fine-tune Qwen3-4B-Instruct-2507 \citep{qwen3technicalreport} on the TableInstruct dataset and evaluate on the TableBench benchmark \citep{wu2025tablebench}.
We compare DLL against DLL-baseline trained using only the observable loss $\mathcal{L}_{\mathrm{obs}}$, namely cross-entropy.
The training and evaluation settings are listed in Appendix~\ref{app:nlp-settings}.
As shown in Table~\ref{tab:tablebench-results}, the untuned model achieves an \textbf{overall mixed score} \citep{wu2025tablebench} of 17.90; DLL-baseline scores 25.61, whereas DLL reaches 26.41, representing an additional improvement of 0.80 points (a 3.1\% relative improvement).
Two representative task categories illustrate the additional improvements:
\begin{itemize}
    \item \textbf{Numerical reasoning:}
    DLL reaches an exact-match (EM) score of 18.89\%, compared with 18.14\% for DLL-baseline and 10.83\% for the untuned model.
    While DLL-baseline improves EM by 7.31 percentage points over the untuned model, DLL yields an additional 0.75 percentage points improvement.
    \item \textbf{Data analysis:}
    DLL achieves a score of 24.41, whereas DLL-baseline reaches 23.24 and the untuned model scores 15.86. 
    Therefore, DLL extends the 7.38 points improvement from DLL-baseline by a further 1.17 points.
\end{itemize}

Fact-checking EM is tied for DLL-baseline and DLL (78.12\%), whereas visualization Pass@1 decreases from 34.00\% with DLL-baseline to 32.00\% with DLL, a decline of 2.00 percentage points for DLL.

\begin{table}[htbp]
\centering
\caption{\textbf{TableBench results.}
Comparison of the untuned Qwen3-4B-Instruct-2507 \citep{qwen3technicalreport}, DLL-baseline fine-tuned, and DLL fine-tuned.
Higher is better; \textbf{bold} marks the best result in each column.}
\label{tab:tablebench-results}
\small
\setlength{\tabcolsep}{4pt}
\renewcommand{\arraystretch}{1.15}
\resizebox{\linewidth}{!}{%
\begin{tabular*}{\linewidth}{@{\extracolsep{\fill}}lrrrrr@{}}
\toprule
Model & \shortstack[r]{Fact-checking\\EM (\%)} & \shortstack[r]{Numerical\\EM (\%)} & \shortstack[r]{Data analysis\\Mixed score} & \shortstack[r]{Visualization\\Pass@1 (\%)} & \shortstack[r]{Overall\\Mixed score} \\
\midrule
Qwen3-4B-Instruct & 63.54 & 10.83 & 15.86 & \textbf{38.00} & 17.90 \\
Qwen3-4B-Instruct w/ DLL-baseline & 78.12 & 18.14 & 23.24 & 34.00 & 25.61 \\
Qwen3-4B-Instruct w/ DLL & \textbf{78.12} & \textbf{18.89} & \textbf{24.41} & 32.00 & \textbf{26.41} \\
\bottomrule
\end{tabular*}%
}
\end{table}

\subsection{LoRA Fine-tuning on CTI-MCQ and CTI-RCM}
\label{cyber}

We also use DLL to fine-tune Qwen3-4B-Instruct-2507 \citep{qwen3technicalreport} with LoRA \citep{hu2021lora} for cybersecurity evaluation on CTI-MCQ (2,500 questions) and CTI-RCM (1,000 questions) from CTI-Bench \citep{alam2024ctibench}.
CTI-MCQ assesses cybersecurity knowledge through multiple-choice questions, while CTI-RCM evaluates vulnerability classification by mapping vulnerability descriptions to Common Weakness Enumeration (CWE) categories \citep{alam2024ctibench}.
DLL-baseline uses only the observable loss $\mathcal{L}_{\mathrm{obs}}$, implemented as cross-entropy, whereas DLL retains this objective and adds latent supervision $\mathcal{L}_{\mathrm{lat}}$ and self-purification loss $\mathcal{L}_{\mathrm{pur}}$.
We follow the zero-shot instruction-following protocol used in Foundation-Sec \citep{kassianik2025foundationsec} and compare DLL against DLL-baseline.
The training and evaluation settings are likewise listed in Appendix~\ref{app:nlp-settings}.
The reported $\pm$ values denote standard deviations across repeated evaluations.
As shown in Table~\ref{tab:cybersec-results}, DLL achieves higher accuracy than DLL-baseline on both tasks:
\begin{itemize}
    \item \textbf{CTI-MCQ:}
    DLL reaches $60.55\% \pm 0.41\%$, whereas DLL-baseline reaches $58.68\% \pm 0.29\%$.
    This corresponds to a 1.87 additional percentage points increase from DLL-baseline to DLL.
    \item \textbf{CTI-RCM:}
    DLL reaches $69.14\% \pm 0.51\%$, outperforming DLL-baseline ($66.64\% \pm 0.23\%$) by $2.50$ percentage points.
\end{itemize}

\begin{table}[htbp]
\centering
\caption{\textbf{CTI-MCQ and CTI-RCM results.}
Accuracy (\%) on CTI-MCQ and CTI-RCM, reported as mean $\pm$ sample standard deviation over five repeated evaluations of each model.
Higher is better; \textbf{bold} marks the highest mean in each task.
The untuned model and DLL-baseline follow the CyberSecQwen-4B \citep{cybersecqwen2026} implementation and evaluation.}
\label{tab:cybersec-results}
\small
\setlength{\tabcolsep}{4pt}
\renewcommand{\arraystretch}{1.15}
\begin{tabular*}{0.8\linewidth}{@{\extracolsep{\fill}}lcc@{}}
\toprule
Model & CTI-MCQ & CTI-RCM \\
      & Accuracy (\%) & Accuracy (\%) \\
\midrule
Qwen3-4B-Instruct & 42.89 $\pm$ 1.70 & 51.98 $\pm$ 0.34 \\
Qwen3-4B-Instruct w/ DLL-baseline & 58.68 $\pm$ 0.29 & 66.64 $\pm$ 0.23 \\
Qwen3-4B-Instruct w/ DLL & \textbf{60.55 $\pm$ 0.41} & \textbf{69.14 $\pm$ 0.51} \\
\bottomrule
\end{tabular*}
\end{table}

\subsection{Post-Training Evaluation on GIFT-Eval}
\label{gift_eval}
We use DLL to post-train the decoder-only time series foundation models, Toto-2.0-313m and Toto-2.0-2.5B \citep{khwaja2026toto2}, with 13 datasets from \textit{GiftEval Pre-training datasets} \citep{aksu2024gifteval} and \textit{Chronos datasets} \citep{ansari2024chronos} (details listed in Appendix~\ref{app:toto-posttrain-data}).
The loss terms of DLL ($\mathcal{L}_{\mathrm{obs}}, \mathcal{L}_{\mathrm{lat}}$, and $\mathcal{L}_{\mathrm{pur}}$) uniformly inherit the pinball loss from the pre-training stage of Toto-2.0 \citep{khwaja2026toto2}.
The DLL-baseline variant is implemented under the same setting as DLL, but is post-trained using only the observable loss $\mathcal{L}_{\mathrm{obs}}$ to serve as an ablation baseline.
The post-training configurations are listed in Appendix~\ref{app:toto-posttrain-config}.
As shown in Table~\ref{tab:gifteval}, post-training with DLL consistently improves both MASE and CRPS across both model scales (313m and 2.5B) on the GIFT-Eval benchmark: 
\begin{itemize}
\item \textbf{MASE performance in Table~\ref{tab:gifteval_mase}:} 
On \textit{Toto-2.0-313m} \citep{khwaja2026toto2}, DLL reduces MASE from 0.703 to 0.700,
approaching the 0.699 MASE of the $\sim3\times$ larger \textit{Toto-2.0-1B} base model \citep{khwaja2026toto2}, 
while 
DLL-baseline only reaches an MASE of 0.702. On \textit{Toto-2.0-2.5B} \citep{khwaja2026toto2}, 
DLL reduces MASE from 0.696 to 0.694, approaching \textit{Timer-S1} \citep{liu2026timers1} and \textit{tafsut} \citep{sisalem2026tafsut} (0.693 MASE), 
the immediate next-ranked entries on the leaderboard,
whereas DLL-baseline shows no improvement.
\item \textbf{CRPS performance in Table~\ref{tab:gifteval_crps}:} 
On \textit{Toto-2.0-313m} \citep{khwaja2026toto2}, DLL reduces CRPS from 0.481 to 0.480, while 
DLL-baseline yields no gain over the base model. 
On \textit{Toto-2.0-2.5B} \citep{khwaja2026toto2}, DLL further reduces CRPS from 0.476
down to 0.473, surpassing the next entry \textit{t0-beta} (0.474) \citep{t0beta2026}, whereas DLL-baseline only reaches 0.475.
\end{itemize}

\begin{table}[htbp]
  \centering
  \caption{
  \textbf{Post-training performance on the GIFT-Eval benchmark.}
The non-DLL results (marked by \textsuperscript{*}) correspond to a contiguous sequence of entries
on the current GIFT-Eval 
leaderboard \citep{gifteval_leaderboard}, starting from Toto-2.0-313m.
\colorbox{tablegray}{Gray} indicates the original Toto-2.0-313m and
Toto-2.0-2.5B on the leaderboard, and \colorbox{tableblue}{\textbf{Blue}} 
shows the results of these Toto-2.0 models post-trained with DLL and DLL-baseline.
  }
  \label{tab:gifteval}
  \small
  \renewcommand{\arraystretch}{1.0}

  \begin{subtable}[t]{0.45\textwidth}
    \centering
    \caption{\textbf{MASE performance.} Lower MASE indicates better performance.}
    \label{tab:gifteval_mase}
    \setlength{\tabcolsep}{5pt}
    \begin{tabular}{lc}
      \toprule
      \textbf{Model} & \textbf{MASE} \\
      \midrule
      \rowcolor{tablegray} Toto-2.0-313m\textsuperscript{*} & 0.703 \\
      \rowcolor{tableblue} \textbf{Toto-2.0-313m w/ DLL-baseline} & 0.702 \\
      \rowcolor{tableblue} \textbf{Toto-2.0-313m w/ DLL} & 0.700 \\
      Toto-2.0-1B\textsuperscript{*} & 0.699 \\
      Chronos-2\textsuperscript{*} & 0.698 \\
      \rowcolor{tablegray} Toto-2.0-2.5B\textsuperscript{*} & 0.696 \\
      \rowcolor{tableblue} \textbf{Toto-2.0-2.5B w/ DLL-baseline} & 0.696 \\
      \rowcolor{tableblue} \textbf{Toto-2.0-2.5B w/ DLL} & 0.694 \\
      Timer-S1\textsuperscript{*} & 0.693 \\
      tafsut\textsuperscript{*} & 0.693 \\
      \bottomrule
    \end{tabular}
  \end{subtable}%
  \hfill
  \begin{subtable}[t]{0.45\textwidth}
    \centering
    \caption{\textbf{CRPS performance.} Lower CRPS indicates better performance.}
    \label{tab:gifteval_crps}
    \setlength{\tabcolsep}{5pt}
    \begin{tabular}{lc}
      \toprule
      \textbf{Model} & \textbf{CRPS} \\
      \midrule
      \rowcolor{tablegray} Toto-2.0-313m\textsuperscript{*} & 0.481 \\
      \rowcolor{tableblue} \textbf{Toto-2.0-313m w/ DLL-baseline} & 0.481 \\
      tafsut\textsuperscript{*} & 0.481 \\
      \rowcolor{tableblue} \textbf{Toto-2.0-313m w/ DLL} & 0.480 \\
      Toto-2.0-1B\textsuperscript{*} & 0.478 \\
      Zeus\textsuperscript{*} & 0.478 \\
      \rowcolor{tablegray} Toto-2.0-2.5B\textsuperscript{*} & 0.476 \\
      \rowcolor{tableblue} \textbf{Toto-2.0-2.5B w/ DLL-baseline} & 0.475 \\
      t0-beta\textsuperscript{*} & 0.474 \\
      \rowcolor{tableblue} \textbf{Toto-2.0-2.5B w/ DLL} & 0.473 \\
      \bottomrule
    \end{tabular}
  \end{subtable}
\end{table}

\subsection{Cross-Backbone Evaluation on Chronos Datasets and TSlib}
\label{chronos_datasets}
We evaluate DLL with extensive Transformer backbones and experimental settings
on Chronos datasets \citep{ansari2024chronos} and TSlib \citep{tslib2023}. 
All experiments adopt an 80:20 train-test split.
As an ablation control, the DLL-baseline variant uses the 
exact same configuration as DLL 
but is trained solely with the observable loss $\mathcal{L}_{\mathrm{obs}}$.
We report \textit{improvement (\%)} as:
\[
    \frac{E_{\mathrm{base}} - E_{\mathrm{DLL}}}{E_{\mathrm{base}}}
    \times 100\%,
\]
where \(E_{\mathrm{base}}\) and \(E_{\mathrm{DLL}}\) denote the 
corresponding error of the DLL-baseline and DLL. 
Larger values indicate stronger error improvement.

As reported in Table~\ref{tab:chronos}, DLL achieves superior performance
than DLL-baseline:
\begin{itemize}
\item \textbf{Cross-backbone training from scratch:} On decoder-only, decoder-MoE and encoder-decoder backbones, DLL is implemented in the \textit{decoder} part as described in Section~\ref{method}. We adopt PatchTST \citep{nie2023time} as the encoder-only implementation (per-dataset results are in Appendix~\ref{app:patchtst-details}). With evaluation on Chronos datasets \citep{ansari2024chronos} and TSlib \citep{tslib2023}, DLL achieves relative error improvements ranging from 0.64\% to 2.20\%, compared to DLL-baseline. On the 30 sub-datasets experiment with decoder-only backbone, DLL obtains 22 wins, 4 ties, and 4 losses (per-dataset results are in Appendix~\ref{app:decoder-only-details}).
\item \textbf{TimesFM 2.5 post-training:} 
We post-train TimesFM 2.5 \citep{das2024decoder}, a decoder-only time series foundation model, 
on Chronos datasets \citep{ansari2024chronos}. 
Under the same post-training setup, DLL-baseline reaches a 
final-checkpoint test loss of 0.2306, while DLL reduces it to 0.2282, corresponding to
an error improvement of 1.04\%.

\end{itemize}

\begin{table}[htbp]
\centering
\caption{
\textbf{Comparative evaluation of DLL against DLL-baseline.}
DLL is implemented with various Transformer backbones on
Chronos datasets \citep{ansari2024chronos} and TSlib \citep{tslib2023}.
The encoder-only architecture adopts PatchTST \citep{nie2023time}.
Additionally, TimesFM 2.5 \citep{das2024decoder} post-training serves as a 
supplementary experiment
to evaluate foundation model post-training performance on Chronos datasets \citep{ansari2024chronos}.
}
\label{tab:chronos}
\small
\setlength{\tabcolsep}{4pt}
\begin{tabular}{@{}lllrrr@{}}
\toprule
Setting / Backbone & Dataset source & Metric & \textbf{DLL-baseline} & \textbf{DLL} & Improvement (\%) \\
\midrule
decoder-only & Chronos datasets  & MSE & 0.7055 & 0.6981 & 1.05 \\
decoder-MoE & Chronos datasets  & MSE & 0.7069 & 0.6971 & 1.38 \\
encoder-decoder & Chronos datasets  & MSE & 0.5527 & 0.5468 & 1.06 \\
decoder-only & 30 Chronos sub-datasets  & avg. MSE & 0.5066 & 0.4954 & 2.20 \\
encoder-only (PatchTST) & 4 TSLib sub-datasets  & avg. MSE & 0.2647 & 0.2630 & 0.64 \\
TimesFM 2.5 & Chronos datasets  & MAE & 0.2306 & 0.2282 & 1.04 \\
\bottomrule
\end{tabular}
\end{table}

\subsection{Ablation Studies on Chronos Datasets}
\label{ablation_studies}
We conduct ablation studies on Chronos datasets \citep{ansari2024chronos} with decoder-only backbone, specifically key component ablation and hyperparameter ablation:

\paragraph{Key Component Ablation.}
Table~\ref{tab:ablation_arch} validates the key components of DLL. 
Removing the self-purification loss \(\mathcal{L}_{\mathrm{pur}}\) degrades MSE/MAE from \(0.6981/0.1457\) to \(0.7047/0.1482\) (+0.95\%/+1.72\% relative error), confirming its critical role in anchoring latent representations. 
Restricting supervision to the first layer increases MSE/MAE to \(0.7036/0.1480\) (+0.79\%/+1.58\%), proving that deep layer supervision is essential. 
Final-layer-only supervision increases MSE/MAE to \(0.7048/0.1482\).
Replacing the latent modules with simple fully connected linear layers (FC-$Q$ and FC-$P$) causes negligible performance drops (+0.11\%/+0.21\% and +0.11\%/+0.27\%), indicating that gains stem primarily from deep latent targets rather than complex module designs. 
Finally, adding a slow-update target network slightly hurts full DLL (MSE/MAE to $0.6989/0.1458$) but stabilizes the shallow-only variant (improving MSE from $0.7036$ to $0.7031$), suggesting that deep layer supervision inherently stabilizes training without needing slow updates.
Visualization is provided in Appendix~\ref{vis}.

\begin{table}[htbp]
\centering
\caption{\textbf{Ablation study on key components.} Performance is evaluated as MSE and MAE. W/o Pur. removes \(\mathcal{L}_{\mathrm{pur}}\); Shallow uses only the first-layer latent target; Shallow + EMA and w/ EMA add a slow-update target branch; FC-Q/FC-P replace the purifier/predictor modules with fully connected linear layers. Final-layer uses only the final-layer latent target.}
\label{tab:ablation_arch}
\footnotesize
\setlength{\tabcolsep}{3.5pt}
\begin{tabular}{lrrrrrrrr}
\toprule
Metric & \textbf{Full DLL} & w/o Pur. & Shallow & \shortstack{Final-layer} & Shallow + EMA & FC-Q & FC-P & w/ EMA \\
\midrule
MSE & \textbf{0.6981} & 0.7047 & 0.7036 & 0.7048 & 0.7031 & 0.6989 & 0.6989 & 0.6989 \\
MAE & \textbf{0.1457} & 0.1482 & 0.1480 & 0.1482 & 0.1475 & 0.1460 & 0.1461 & 0.1458 \\
\bottomrule
\end{tabular}
\end{table}

\paragraph{Hyperparameter Ablation.}
We control one axis at a time: model depth with latent-supervised layers, the number of training data slices, and embedding size. DLL adopts the w/ EMA variant.

\begin{figure}[htbp]
    \centering
    \includegraphics[width=0.85\linewidth]{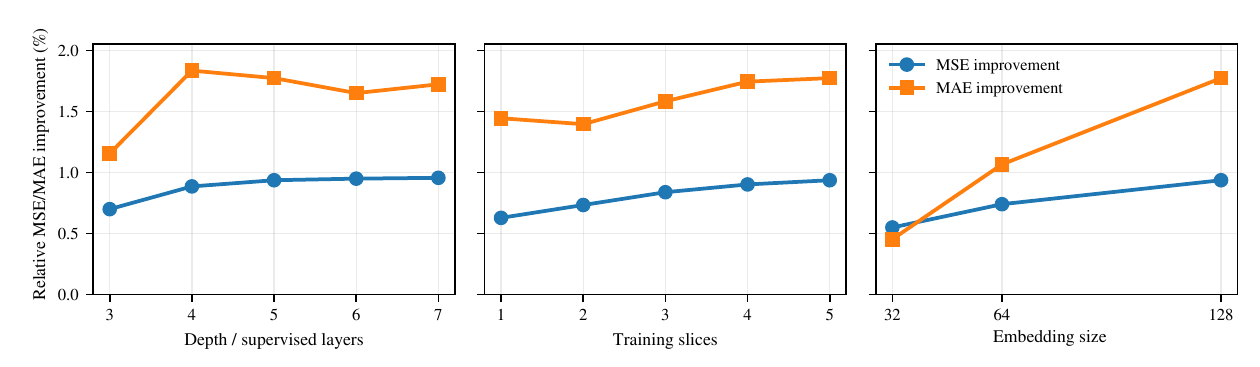}
    \caption{\textbf{Ablation on hyperparameters.}
    Error improvement (\%) of DLL against DLL-baseline is reported across different depths, training slices, and embedding sizes.
    Each group changes one axis while keeping the remaining setting fixed, and vertical axis is the test MSE/MAE improvement (\%).}
    \label{fig:ablation_hyper}
\end{figure}

As Figure~\ref{fig:ablation_hyper} reveals, DLL yields persistent error improvement (\%) as the model becomes deeper, the number of training slices increases, or the embedding size increases. 
Detailed numerical values are in Appendix~\ref{detail_hyper}.

\section{Computational and Memory Efficiency of Training}
\label{efficiency}
We evaluate the training computational and memory efficiency of DLL against DLL-baseline
on two models of different scales and tasks: post-training Toto-2.0-313m as in 
Section~\ref{gift_eval} and LoRA fine-tuning
Qwen3-4B-Instruct-2507 as in Section~\ref{tablebench}. In both settings, DLL-baseline is trained
with the observable loss $\mathcal{L}_{\mathrm{obs}}$ only, whereas DLL adds
layer-wise latent supervision $\mathcal{L}_{\mathrm{lat}}$ and self-purification loss $\mathcal{L}_{\mathrm{pur}}$ over a fraction~$r$ of the backbone layers per
training step (the \emph{layer sample rate}; $r{=}1.0$ supervises every layer by default). Meanwhile, DLL induces no inference-time computational costs.

We measure \textbf{FLOPs/step} in a single forward pass over a cached training
batch. \textbf{Peak Memory} is the maximum
per-device memory allocated during training.
DLL trades a modest compute and memory
overhead for improved task performance over DLL-baseline in both settings,
and~$r$ controls this trade-off:
\begin{itemize}
\item \textbf{Overhead of full DLL:} At $r{=}1.0$, DLL adds about 51--52\% FLOPs/step and
28--31\% peak memory over DLL-baseline on both models, while improving task
performance: on Toto-2.0-313m, MASE decreases from 0.7022 to 0.7001 and CRPS from
0.4814 to 0.4802; on Qwen3-4B-Instruct-2507, the overall mixed score rises from
25.61 to 26.41.
\item \textbf{Layer subsampling savings:} Lowering~$r$ from $1.0$ to $0.3$ cuts
FLOPs/step by roughly 23\% and peak memory by 10--11\% on both models, at a marginal
performance cost (Toto-2.0-313m: MASE from 0.7001 to 0.7005, CRPS from 0.4802 to 0.4803; Qwen3-4B:
overall score from 26.41 to 26.33), preserving most of DLL's improvements while leaving
only about \textbf{16\%} FLOPs/step and \textbf{13--18\%} peak memory of overhead over DLL-baseline.
\end{itemize}

Appendix~\ref{additional_efficiency} presents numerical details and reports the per-step FLOPs, peak
training memory, and task performance of each variant.

\section{Limitations}
\label{limitations}
\paragraph{Lightweight Architecture Design.} 
The current implementation of DLL is intentionally lightweight: the latent prediction module $P_\ell(\cdot)$ and self-purification module $Q_\ell(\cdot)$ primarily rely on simple MLPs. While this design minimizes computational complexity, more expressive auxiliary modules (e.g., attention layers) might better capture complex transitions across deep latent spaces.
\paragraph{Uniform Layer Supervision and Weighting.} 
In our current formulation, every layer $\ell \in \{0, \ldots, L\}$ contributes equally to $\mathcal{L}_{\mathrm{lat}}$ and $\mathcal{L}_{\mathrm{pur}}$ with a fixed weight $1/(L+1)$. In practice, representation dynamics evolve non-uniformly across network depth—shallow layers capture local surface features while deep layers encode semantic context. The current study does not exhaustively optimize layer-selective supervision (e.g., supervising only a subset of deep layers) or dynamic loss weighting schemes.

\section{Conclusion}
\label{conclusion}

This paper introduced \textbf{Deep Latent Learning (DLL)}, a novel training paradigm for autoregressive architectures. DLL leverages contextualized representations in deep network layers as auxiliary supervisory targets. By training the network to predict both future observables and their corresponding layer-wise deep latent states, DLL encourages models to capture rich sequence-wide context without sacrificing granular detail. Extensive evaluations demonstrate that DLL yields consistent performance improvements over established models and DLL-baseline across diverse domains, backbones, and training regimes—all while introducing zero computational cost at inference time.

\subsection*{AI use statement}

We used generative AI tools to polish the language and improve the clarity of the manuscript. We did not use generative AI tools for producing research ideas, experimental results, data, or code. We have reviewed all AI-assisted text. We take responsibility for the final content of this work.

\subsection*{Ethics statement}

This work studies a general training method evaluated on image classification, table reasoning, cybersecurity, and time-series forecasting benchmarks. The cybersecurity experiments assess security knowledge and vulnerability classification. Improved security-related capabilities may have dual-use implications, and model outputs may contain errors or biases inherited from the underlying data and pretrained models. Applications involving security decisions therefore require independent validation and human oversight. Use of the underlying datasets and pretrained models remains subject to their respective licenses and access conditions.

\subsection*{Reproducibility statement}

Section~\ref{method} specifies the DLL architecture and training objectives, and Section~\ref{experiments} describes the evaluation protocols. Appendices~\ref{app:imagenet-config}, \ref{app:nlp-settings}, and \ref{app:toto-posttrain-config} provide training and evaluation configurations, while Appendix~\ref{app:toto-posttrain-data} lists the Toto-2.0 post-training datasets. Per-dataset results, detailed ablations, and efficiency measurements are provided in Appendices~\ref{app:decoder-only-details}, \ref{detail_hyper}, and \ref{additional_efficiency}, respectively.

\bibliography{references}
\bibliographystyle{arxiv}

\clearpage
\appendix

\section{Additional Results of Efficiency}
\label{additional_efficiency}
Table~\ref{tab:efficiency} details the FLOPs, memory, and performance trade-off
across the layer sample rate~$r$ for both settings. Decreasing~$r$ from $1.0$
to $0.3$ reduces FLOPs and peak memory substantially, while task performance
degrades slightly,
confirming that layer subsampling preserves most of the gain at a fraction of
the overhead (Section~\ref{efficiency}).
\begin{table}[htbp]
\centering
\caption{
\textbf{Computational and memory efficiency of DLL.}
Results are grouped by different experiments, post-training on Toto-2.0-313m and LoRA fine-tuning on Qwen3-4B-Instruct-2507. Per-step forward FLOPs and per-device peak training memory, as long as task performance,
are evaluated across the layer sample rate~$r$ ($r{=}1.0$ supervises every backbone layer;
DLL-baseline uses the observable loss only). Lower is better for FLOPs, memory, MASE, and
CRPS; while higher is better for the overall mixed score.
\textbf{Bold} marks the best task performance within
each backbone.
Different from Section~\ref{gift_eval}, MASE and CRPS are rounded to 4 decimal places for more precise comparisons.
}
\label{tab:efficiency}
\small
\resizebox{\linewidth}{!}{%
\begin{tabular}{@{}lcrrcc@{}}
\toprule
\multicolumn{6}{l}{\textbf{Toto-2.0-313m} \;(\textit{GIFT-Eval})} \\
\textbf{Model} & \textbf{Layer Sample Rate~$r$} & \textbf{FLOPs/step (TFLOPs)} & \textbf{Peak Memory (GB)} & \textbf{MASE} & \textbf{CRPS} \\
\midrule
DLL-baseline & none & 0.456 & 21.10 & 0.7022 & 0.4814 \\
\rowcolor{tableblue} DLL & 0.3 & 0.531 & 24.84 & 0.7005 & 0.4803 \\
\rowcolor{tableblue} DLL & 0.5 & 0.569 & 25.49 & 0.7004 & 0.4804 \\
\rowcolor{tableblue} DLL & 1.0 & 0.692 & 27.63 & \textbf{0.7001} & \textbf{0.4802} \\
\midrule
\multicolumn{6}{l}{\textbf{Qwen3-4B-Instruct-2507} \;(\textit{TableBench})} \\
\textbf{Model} & \textbf{Layer Sample Rate~$r$} & \textbf{FLOPs/step (TFLOPs)} & \textbf{Peak Memory (GB)} & \multicolumn{2}{c}{\textbf{\shortstack{Overall\\Mixed score}}} \\
\midrule
DLL-baseline & none & 42.8 & 18.01 & \multicolumn{2}{c}{25.61} \\
\rowcolor{tableblue} DLL & 0.3 & 49.5 & 20.40 & \multicolumn{2}{c}{26.33} \\
\rowcolor{tableblue} DLL & 0.5 & 53.9 & 21.25 & \multicolumn{2}{c}{26.34} \\
\rowcolor{tableblue} DLL & 1.0 & 64.6 & 23.04 & \multicolumn{2}{c}{\textbf{26.41}} \\
\bottomrule
\end{tabular}}
\end{table}

\section{Experimental Settings}
\subsection{ImageNet-1K Pre-training Configurations}
\label{app:imagenet-config}
Table~\ref{tab:dll-pre-train-hparams} lists the ImageNet-1K pre-training configurations of DLL-Base and DLL-Large in Section~\ref{imagenet_classification}, with most settings following NEPA \citep{xu2025nepa}. The two variants share the patch size ($14 \times 14$), total batch size (4096), optimizer (AdamW), precision (bf16), and the ReLU activation of the DLL MLP modules, and differ only in the model backbone (ViT-Base vs.\ ViT-Large) and the number of training epochs (1600 vs.\ 800).

\begin{table}[htbp]
\centering
\caption{\textbf{Pre-training configurations for DLL-Base and DLL-Large on
ImageNet-1K.} Most configurations follow NEPA \citep{xu2025nepa}. DLL MLP activation
is the activation function of self-purification module $Q_\ell(\cdot)$
and deep latent prediction module $P_\ell(\cdot)$.}
\label{tab:dll-pre-train-hparams}
\begin{tabular}{lcc}
\toprule
Hyperparameter & DLL-Base & DLL-Large \\
\midrule
Model backbone          & ViT-Base  & ViT-Large \\
Learning rate    & $3\times10^{-4}$  & $3\times10^{-4}$ \\
Patch size             & $14 \times 14$ & $14 \times 14$ \\ 
Total batch size      & 4096              & 4096 \\
Training epochs       & 1600    & 800 \\
Optimizer             & AdamW     & AdamW \\
Precision             & bf16              & bf16 \\
EMA decay rate        & 0.9999      &    0.9999 \\
DLL MLP activation   & ReLU              & ReLU \\
\bottomrule
\end{tabular}
\end{table}

\subsection{Qwen3-4B-Instruct-2507 Post-training Configurations}
\label{app:nlp-settings}

\paragraph{Training Settings.}

Table~\ref{tab:nlp-training} summarizes the training settings for the TableBench and CyberSec (CTI-MCQ and CTI-RCM \citep{alam2024ctibench}) experiments as in Section~\ref{tablebench} and \ref{cyber}.
Both use Qwen3-4B-Instruct-2507 \citep{qwen3technicalreport} with LoRA \citep{hu2021lora} applied to the attention query, key, value, and output projections and the MLP gate, up, and down projections.

\begin{table}[htbp]
\centering
\caption{\textbf{Training settings of Qwen3-4B-Instruct-2507 post-training.}
Configurations of the runs used for the TableBench and CyberSec results. The CyberSec configuration is inherited from CyberSecQwen-4B \citep{cybersecqwen2026}.}
\label{tab:nlp-training}
\small
\setlength{\tabcolsep}{3pt}
\renewcommand{\arraystretch}{1.1}
\begin{tabular*}{\linewidth}{@{\extracolsep{\fill}}lcc@{}}
\toprule
Parameter & TableBench & CyberSec \\
\midrule
Training epochs & 1 & 10 \\
Learning rate & $5\times10^{-6}$ & $5\times10^{-5}$ \\
LoRA rank / alpha & 64 / 64 & 64 / 64 \\
LoRA dropout & 0.05 & 0.05 \\
Max. training tokens & 10,240 & 4,096 \\
Precision & bf16 & bf16 \\
\bottomrule
\end{tabular*}
\end{table}

For TableBench \citep{wu2025tablebench}, both models are fine-tuned on TableInstruct \citep{wu2025tablebench}.
CyberSec \citep{alam2024ctibench} uses the project's vulnerability-classification and synthetic cybersecurity question-answering corpora.
Both DLL runs use DLL-specific sampled supervision at Transformer layers $4, 8, 12, 16, 20, 24, 28, 32,$ and $36$.
\paragraph{Evaluation Settings.}

Table~\ref{tab:nlp-evaluation} lists the evaluation settings used for the untuned model, DLL-baseline, and DLL.
TableBench \citep{wu2025tablebench} evaluation covers all $886$ questions and uses the official task-specific metrics and overall mixed score.
For CTI-MCQ and CTI-RCM from CTI-Bench \citep{alam2024ctibench}, accuracy uses all questions as the denominator, with unparseable answers counted as incorrect.
We report the mean and sample standard deviation over five repeated evaluations of each fixed model.

\begin{table}[htbp]
\centering
\caption{\textbf{Evaluation settings of Qwen3-4B-Instruct-2507 post-training.}
Within each task, the listed settings apply to the untuned model, DLL-baseline, and DLL.
SD denotes sample standard deviation across repeated evaluations of the same model.
CTI-MCQ and CTI-RCM settings are inherited from CyberSecQwen-4B \citep{cybersecqwen2026}}
\label{tab:nlp-evaluation}
\small
\setlength{\tabcolsep}{4pt}
\renewcommand{\arraystretch}{1.15}
\begin{tabular*}{\linewidth}{@{\extracolsep{\fill}}lccc@{}}
\toprule
Parameter & TableBench & CTI-MCQ & CTI-RCM \\
\midrule
Questions per evaluation & 886 & 2,500 & 1,000 \\
Input format & Chat & Chat & Chat \\
Prompt protocol & DP & IFT & IFT \\
Decoding & Greedy & Sampling & Sampling \\
Temperature & N/A & 0.3 & 0.3 \\
Max. generated tokens & 8,000 & 512 & 512 \\
Evaluations per model & 1 & 5 & 5 \\
Aggregation & Single-run score & Mean $\pm$ SD & Mean $\pm$ SD \\
\bottomrule
\end{tabular*}
\par\smallskip
\begin{minipage}{\linewidth}
\footnotesize
DP denotes direct prompting; IFT denotes the instruction-following chat protocol.
Temperature is not applicable to the greedy TableBench runs.
\end{minipage}
\end{table}

\subsection{Toto-2.0 Post-training Configurations}
\label{app:toto-posttrain-config}
Table~\ref{tab:toto2-finetune-hparams} lists the key post-training configurations of Toto-2.0-313m and Toto-2.0-2.5B \citep{khwaja2026toto2} used in Section~\ref{gift_eval}, shared by DLL and DLL-baseline. 

Both models are post-trained for 2 epochs in fp32 precision with a patch size of 32 and a context length of 192 (i.e., $32 \times 6$ patches). 

Toto-2.0-313m is trained with DDP, while Toto-2.0-2.5B adopts DeepSpeed ZeRO Stage 2 \citep{rajbhandari2020zero}.

To avoid test-data leakage, Toto-2.0 post-training uses only the train/validation portions obtained with the official GIFT-Eval Dataset splitting procedure, preserving its temporal boundaries and reserving the test portions exclusively for leaderboard evaluation \citep{aksu2024gifteval}.

\begin{table}[htbp]
\centering
\caption{\textbf{Key post-training configurations for Toto-2.0-313m and\
Toto-2.0-2.5B.}}
\label{tab:toto2-finetune-hparams}
\begin{tabular}{lcc}
\toprule
Hyperparameter & Toto2-313m & Toto2-2.5B \\
\midrule
Pretrained model        & toto-2.0-313m & toto-2.0-2.5b \\
Learning rate           & $4\times10^{-5}$ & $4\times10^{-5}$ \\
Strategy                & DDP & DeepSpeed ZeRO Stage 2 \\
Precision               & fp32 & fp32 \\
Patch size              & 32 & 32 \\
Context length          & 192 \;($32\times6$) & 192 \;($32\times6$) \\
Epochs                  & 2 & 2 \\
DLL MLP activation   & ReLU              & ReLU \\
\bottomrule
\end{tabular}
\end{table}

\subsection{Toto-2.0 Post-Training Datasets}
\label{app:toto-posttrain-data}
Table~\ref{tab:toto-posttrain-data} lists the 13 datasets 
from Chronos datasets \citep{ansari2024chronos} and GIFT-Eval Pre-training datasets \citep{aksu2024gifteval}
that are
used to post-train 
Toto-2.0-313m and Toto-2.0-2.5B in Section~\ref{gift_eval}.

\begin{table}[htbp]
\centering
\caption{
\textbf{Toto-2.0 post-training datasets.}
The 13 datasets from Chronos datasets \citep{ansari2024chronos} and GIFT-Eval Pre-training datasets \citep{aksu2024gifteval}.
}
\label{tab:toto-posttrain-data}
\small
\setlength{\tabcolsep}{26pt}
\renewcommand{\arraystretch}{1.1}
\begin{tabular}{@{}ll@{}}
\toprule
Dataset & Frequency \\
\midrule
m4\_hourly & Hourly \\
m4\_daily & Daily \\
m4\_weekly & Weekly \\
m4\_monthly & Monthly \\
m4\_quarterly & Quarterly \\
electricity\_15min & 15-min \\
monash\_kdd\_cup\_2018 & Hourly \\
monash\_covid\_deaths & Daily \\
monash\_m1\_quarterly & Quarterly \\
monash\_saugeenday & Daily \\
monash\_temperature\_rain & Daily \\
fred\_md & Monthly \\
nn5\_daily\_with\_missing & Daily \\
\bottomrule
\end{tabular}
\end{table}

\section{Supplementary Experimental Results}
\subsection{Decoder-only 30-sub-dataset improvement distribution}
\label{app:decoder-only-details}
\begin{figure}[htbp]
    \centering
    \includegraphics[width=1\linewidth]{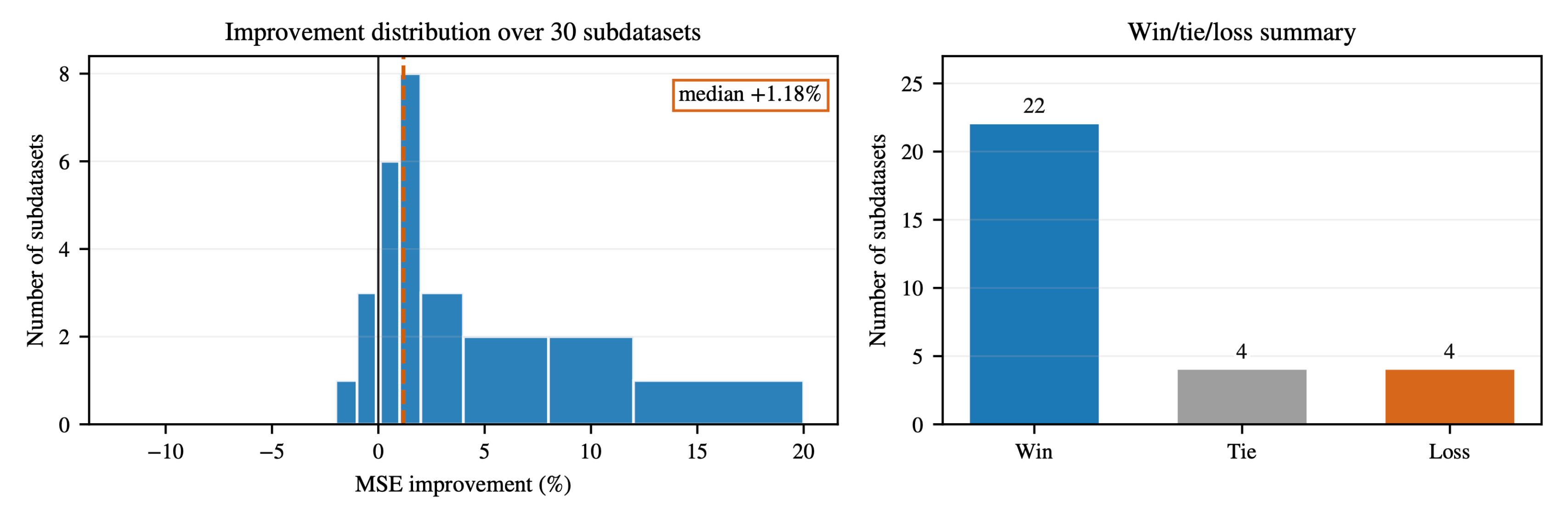}
    \caption{\textbf{Improvement distribution and win/tie/loss summary over 30 sub-datasets.} The left panel reports the relative test MSE improvement for each sub-dataset, and the right panel summarizes the number of wins, ties, and losses. DLL improves on most sub-datasets, indicating that the aggregate improvement is not driven by a single sub-dataset.}
    \label{fig:small_dataset_gains}
\end{figure}

Figure~\ref{fig:small_dataset_gains} details the per-dataset results underlying the win/tie/loss summary reported in Section~\ref{chronos_datasets}: for each of the 30 decoder-only sub-dataset pairs, it plots the relative test MSE improvement of DLL over DLL-baseline, computed as defined in Section~\ref{chronos_datasets}. Improvements within \(\pm 0.1\) percentage points are treated as ties, yielding 22 wins, 4 ties, and 4 losses. The per-dataset numerical values are listed in Table~\ref{tab:decoder-only-results}.

\begin{table}[htbp]
\centering
\caption{\textbf{Decoder-only paired test MSE results over the 30 sub-datasets}.
Relative improvement is computed as $(E_{\mathrm{base}} - E_{\mathrm{DLL}})/E_{\mathrm{base}} \times 100\%$ within each dataset.
Following the main-paper win/tie/loss threshold, changes within $\pm 0.1$ percentage points are treated as ties.
The last row reports the average DLL-baseline MSE, average DLL MSE, and the relative percentage point improvement of the two averages.}
\label{tab:decoder-only-results}
\small
\setlength{\tabcolsep}{3pt}
\renewcommand{\arraystretch}{1.05}
\begin{tabular*}{\linewidth}{@{\extracolsep{\fill}}lrrrc@{}}
\toprule
Dataset & \textbf{DLL MSE} & \textbf{DLL-Baseline MSE} & Improvement (\%) & Outcome \\
\midrule
\texttt{dominick} & 0.5898 & 0.6152 & 4.14 & Win \\
\texttt{ercot} & 0.7347 & 0.9021 & 18.56 & Win \\
\texttt{exchange\_rate} & 0.3809 & 0.3842 & 0.84 & Win \\
\texttt{m4\_daily} & 0.0583 & 0.0587 & 0.68 & Win \\
\texttt{m4\_monthly} & 0.1678 & 0.1731 & 3.07 & Win \\
\texttt{m4\_yearly} & 0.5942 & 0.5967 & 0.42 & Win \\
\texttt{m5} & 0.6409 & 0.6509 & 1.55 & Win \\
\texttt{mexico\_city\_bikes} & 0.4926 & 0.4929 & 0.07 & Tie \\
\texttt{monash\_car\_parts} & 0.7818 & 0.7824 & 0.09 & Tie \\
\texttt{monash\_cif\_2016} & 0.5594 & 0.5695 & 1.78 & Win \\
\texttt{monash\_covid\_deaths} & 0.0421 & 0.0462 & 8.93 & Win \\
\texttt{monash\_electricity\_hourly} & 0.0513 & 0.0510 & -0.59 & Loss \\
\texttt{monash\_electricity\_weekly} & 0.0742 & 0.0750 & 1.10 & Win \\
\texttt{monash\_hospital} & 0.1890 & 0.1888 & -0.09 & Tie \\
\texttt{monash\_kdd\_cup\_2018} & 1.9658 & 1.9671 & 0.07 & Tie \\
\texttt{monash\_london\_smart\_meters} & 0.7399 & 0.7452 & 0.71 & Win \\
\texttt{monash\_m1\_yearly} & 1.3608 & 1.3713 & 0.77 & Win \\
\texttt{monash\_m3\_monthly} & 0.3988 & 0.4051 & 1.54 & Win \\
\texttt{monash\_m3\_quarterly} & 0.5699 & 0.5635 & -1.14 & Loss \\
\texttt{monash\_m3\_yearly} & 0.8053 & 0.8156 & 1.26 & Win \\
\texttt{monash\_nn5\_weekly} & 0.3570 & 0.3579 & 0.25 & Win \\
\texttt{monash\_tourism\_monthly} & 0.3024 & 0.3137 & 3.58 & Win \\
\texttt{monash\_tourism\_quarterly} & 1.0349 & 1.0535 & 1.76 & Win \\
\texttt{monash\_traffic} & 0.3835 & 0.3822 & -0.32 & Loss \\
\texttt{nn5} & 0.3325 & 0.3389 & 1.89 & Win \\
\texttt{taxi\_1h} & 0.3129 & 0.3119 & -0.35 & Loss \\
\texttt{taxi\_30min} & 0.3526 & 0.3618 & 2.55 & Win \\
\texttt{uber\_tlc\_daily} & 0.0806 & 0.0844 & 4.54 & Win \\
\texttt{weatherbench\_daily} & 0.2596 & 0.2857 & 9.14 & Win \\
\texttt{weatherbench\_weekly} & 0.2496 & 0.2529 & 1.30 & Win \\
\midrule
\textbf{Average} & \textbf{0.4954} & \textbf{0.5066} & \textbf{2.20} & \textbf{22 W / 4 T / 4 L} \\
\bottomrule
\end{tabular*}
\end{table}

\subsection{Details of Hyperparameter Ablation}
\label{detail_hyper}
Table \ref{tab:scaling_analysis} reports the detailed numerical results of hyperparameter ablation in Section~\ref{ablation_studies}. Each group changes one axis while keeping the remaining settings fixed. DLL is implemented with EMA.

\begin{table}[htbp]
\centering
\caption{\textbf{Hyperparameter ablation on decoder-only backbone.} Each group changes one axis while keeping other settings fixed. For the depth axis, the number of latent-supervised layers increases with model depth. \textbf{Bold} indicates the results of default setting.}
\label{tab:scaling_analysis}
\footnotesize
\setlength{\tabcolsep}{4pt}
\begin{tabular}{llrrrr}
\toprule
Controlled axis & Value & Baseline MSE & w/ DLL MSE & Baseline MAE & w/ DLL MAE \\
\midrule
Depth / supervised layers
& 3 & 0.7072 & 0.7022 & 0.1493 & 0.1476 \\
& 4 & 0.7072 & 0.7009 & 0.1495 & 0.1468 \\
& 5 (default) & \textbf{0.7055} & \textbf{0.6989} & \textbf{0.1484} & \textbf{0.1458} \\
& 6 & 0.7060 & 0.6993 & 0.1484 & 0.1460 \\
& 7 & 0.7059 & 0.6991 & 0.1481 & 0.1456 \\
\midrule
Training data slices
& 1 & 0.7186 & 0.7141 & 0.1546 & 0.1524 \\
& 2 & 0.7101 & 0.7049 & 0.1506 & 0.1485 \\
& 3 & 0.7073 & 0.7014 & 0.1494 & 0.1470 \\
& 4 & 0.7059 & 0.6995 & 0.1487 & 0.1461 \\
& 5 (default) & \textbf{0.7055} & \textbf{0.6989} & \textbf{0.1484} & \textbf{0.1458} \\
\midrule
Embedding sizes
& 32 & 0.7275 & 0.7235 & 0.1600 & 0.1593 \\
& 64 & 0.7171 & 0.7118 & 0.1545 & 0.1528 \\
& 128 (default) & \textbf{0.7055} & \textbf{0.6989} & \textbf{0.1484} & \textbf{0.1458} \\
\bottomrule
\end{tabular}
\end{table}

\subsection{Visualization of Key Component Ablation}
\label{vis}
\begin{figure}[htbp]
    \centering
    \includegraphics[width=0.90\linewidth]{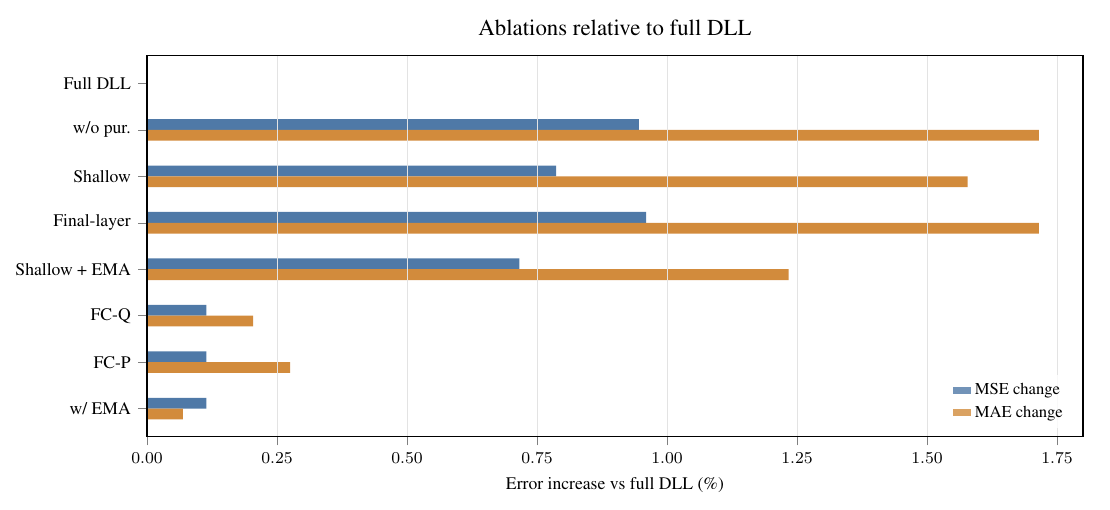}
    \caption{\textbf{Key components ablation visualization.} The horizontal axis is the percentage point increase of relative error over full DLL.}
    \label{fig:ablation_deltas}
\end{figure}

To complement the numerical results of key component ablation in Section~\ref{ablation_studies}, Figure~\ref{fig:ablation_deltas} visualizes the relative error increases over full DLL in percentage points.
Farther right indicates stronger degradation from full DLL.

\subsection{Condition Number Analysis}
\label{app:condition-number}

We compare NEPA-Base \citep{xu2025nepa} and DLL-Base through the $2$-norm condition number of the patch embedding projection during training.
We flatten the projection weights into a matrix $W$, with one row per output channel, and compute
\[
    \kappa_2(W) = \frac{\sigma_{\max}(W)}{\sigma_{\min}(W)},
\]
where $\sigma_{\max}(W)$ and $\sigma_{\min}(W)$ are the largest and smallest singular values, respectively.
This ratio measures the relative scaling of the most amplified and most compressed input directions; larger values may suggest a greater risk of representation collapse \citep{jing2022understanding}.

\begin{figure}[htbp]
    \centering
    \includegraphics[width=\linewidth]{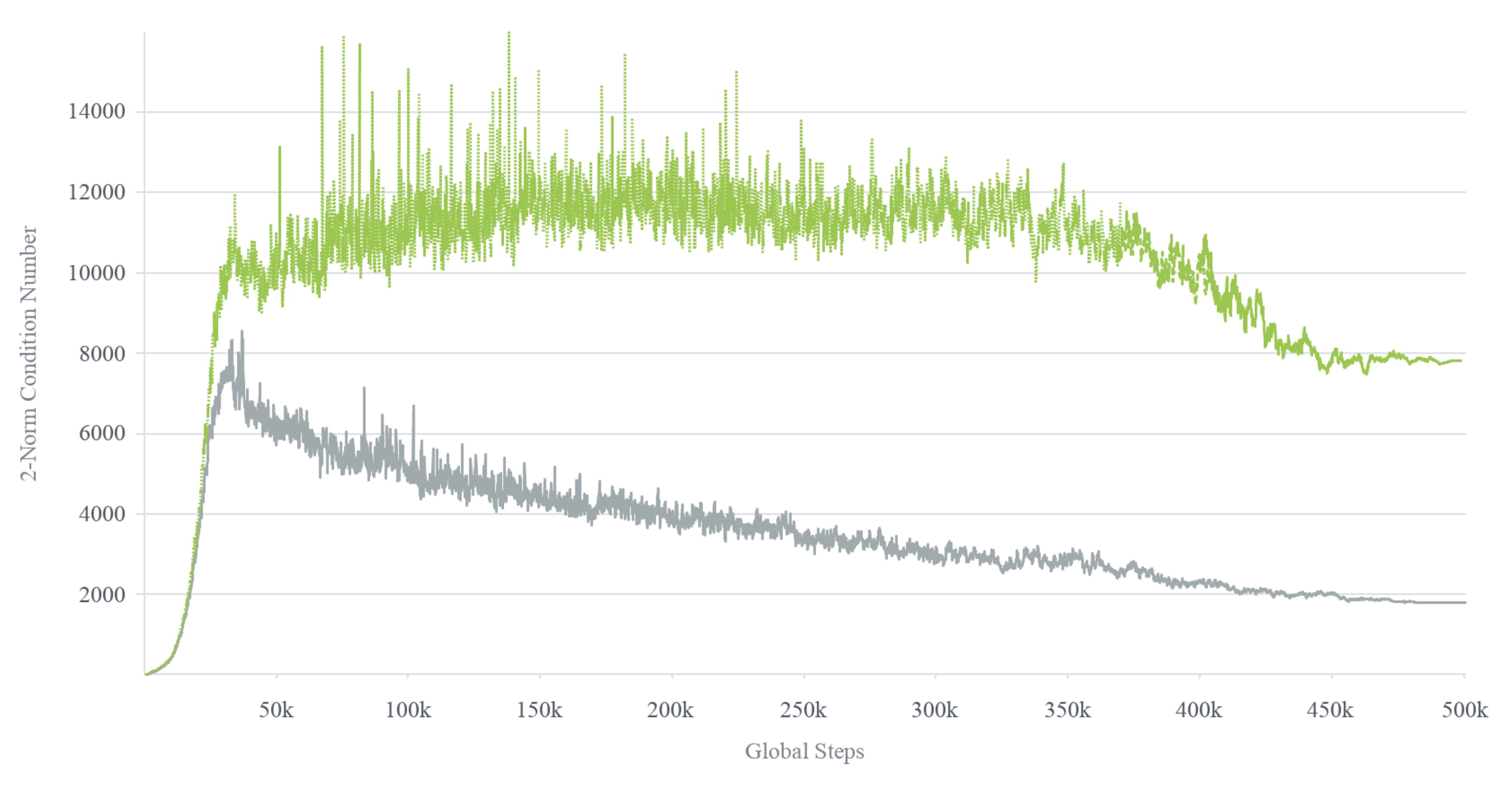}
    \caption{\textbf{Spectral conditioning of the patch embedding projection.}
    The $2$-norm condition number $\kappa_2$ of the flattened projection weight matrix is plotted against training steps for \textbf{NEPA-Base (green)} and \textbf{DLL-Base (gray)}.
    After the initial rise, DLL-Base maintains a lower condition number and shows an overall decline during training.}
    \label{fig:condition-number}
\end{figure}

As shown in Figure~\ref{fig:condition-number}, DLL-Base maintains a substantially lower $\kappa_2$ after the initial rise.
NEPA-Base \citep{xu2025nepa} remains around $10{,}000$--$12{,}000$ for much of training, with large fluctuations, whereas DLL-Base shows an overall decline after its early peak.
Near the end of training, DLL-Base reaches approximately $1{,}800$, compared with $7{,}800$ for NEPA-Base \citep{xu2025nepa}.

The lower $\kappa_2$ for DLL-Base indicates a smaller ratio between the extreme singular values and less severe compression relative to the most amplified direction.
These results indicate substantially better spectral conditioning under DLL-Base, consistent with alleviated representation collapse at the patch embedding projection \citep{jing2022understanding}.

\subsection{Encoder-only PatchTST Results}
\label{app:patchtst-details}
Table~\ref{tab:patchtst-results} provides the per-dataset results for the encoder-only PatchTST \citep{nie2023time} experiment in Section~\ref{chronos_datasets}.
DLL achieves lower MSE than DLL-baseline on all four datasets, with relative reductions ranging from 0.08\% on Traffic to 1.54\% on ETTm2.
The average MSE decreases from 0.2647 to 0.2630, corresponding to the 0.64\% improvement reported in the main text.

\begin{table}[htbp]
\centering
\caption{\textbf{Encoder-only PatchTST test MSE results.}
Relative MSE improvement is computed as $(E_{\mathrm{base}} - E_{\mathrm{DLL}})/E_{\mathrm{base}} \times 100\%$, following Section~\ref{chronos_datasets}.
The last row reports the average MSEs and the corresponding relative improvement. Lower MSE is better.}
\label{tab:patchtst-results}
\small
\setlength{\tabcolsep}{5pt}
\begin{tabular*}{\linewidth}{@{\extracolsep{\fill}}lrrr@{}}
\toprule
Dataset & \textbf{DLL MSE} & DLL-Baseline MSE & MSE Improvement (\%) \\
\midrule
ETTm1   & 0.3005 & 0.3037 & 1.06 \\
ETTm2   & 0.1719 & 0.1746 & 1.54 \\
Traffic & 0.4221 & 0.4224 & 0.08 \\
Weather & 0.1573 & 0.1581 & 0.51 \\
\midrule
\textbf{Average} & \textbf{0.2630} & \textbf{0.2647} & \textbf{0.64} \\
\bottomrule
\end{tabular*}
\end{table}

\end{document}